%% file: main.tex
\documentclass[10pt,twocolumn,letterpaper]{article}
\usepackage[pagenumbers]{cvpr}
\usepackage{placeins}
\usepackage{stfloats}
\usepackage{tabularx}
\definecolor{cvprblue}{rgb}{0.21,0.49,0.74}
\usepackage[breaklinks,colorlinks,allcolors=cvprblue]{hyperref}
\hypersetup{
  pdftitle={SpatioSight: From Motion Intent to Spatially Informed Flight Actions for Aerial Vision-Language Navigation},
  pdfauthor={Li Zhen; Zhongrui You; Junli Liu; Bin Zhao; Zhigang Wang; Xuelong Li},
  pdfsubject={Aerial vision-language navigation},
  pdfkeywords={SpatioSight, aerial navigation, vision-language-action, spatial world model}
}
\title{SpatioSight: From Motion Intent to Spatially Informed Flight Actions for Aerial Vision-Language Navigation}
\input{authors}
\input{masthead}

\begin{document}
\raggedbottom
\maketitle
\suppressfloats[t]
\begin{figure}[t]
\centering
\includegraphics[width=\columnwidth]{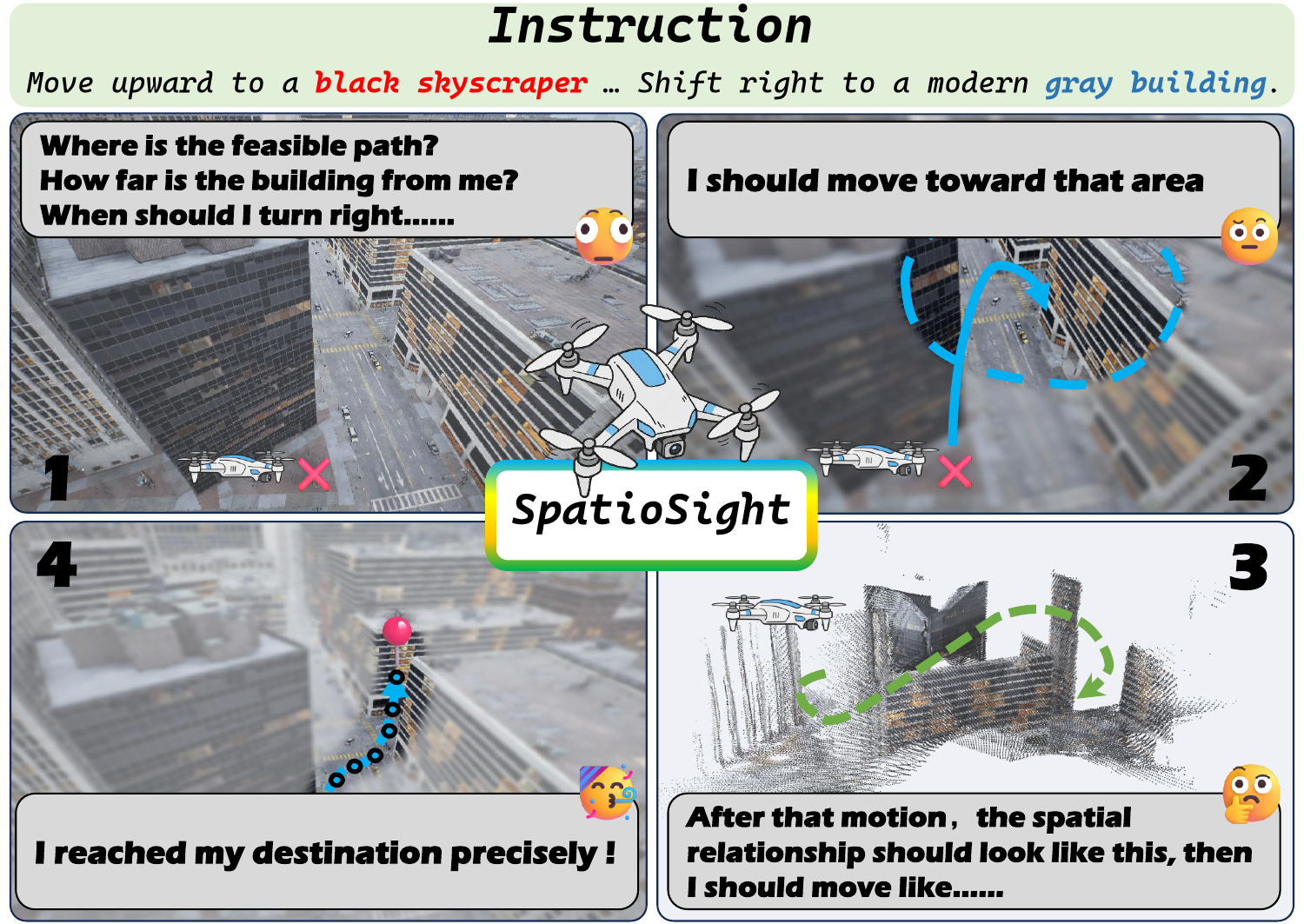}
\caption{\textbf{Conceptual illustration of SpatioSight.} In open 3D environments without visually identifiable traversable surfaces, SpatioSight combines coarse motion intent and anticipated scene geometry to inform fine-grained action generation.}
\label{fig:geometric_anticipation}
\end{figure}
\input{sec/0_abstract}
\input{sec/1_intro}
\input{sec/2_related_work}
\input{sec/3_method}
\input{sec/4_experiments}

\input{sec/5_conclusion}
\FloatBarrier
{
\small
\bibliographystyle{ieeenat_abbrev}
\bibliography{main}
}
\clearpage
\appendix
\setcounter{figure}{0}
\setcounter{table}{0}
\setcounter{equation}{0}
\renewcommand{\thefigure}{S\arabic{figure}}
\renewcommand{\thetable}{S\arabic{table}}
\renewcommand{\theequation}{S\arabic{equation}}
\renewcommand{\theHfigure}{supp.\arabic{figure}}
\renewcommand{\theHtable}{supp.\arabic{table}}
\renewcommand{\theHequation}{supp.\arabic{equation}}
\graphicspath{{supplementary/figures/}}
\input{supplementary/sec/implementation}
\input{supplementary/sec/deployment}
\end{document}

%% file: authors.tex
\author{%
Li Zhen\textsuperscript{1,2}\quad
Zhongrui You\textsuperscript{3,2}\quad
Junli Liu\textsuperscript{4}\\[3pt]
Bin Zhao\textsuperscript{2,4}\quad
Zhigang Wang\textsuperscript{2,*}\quad
Xuelong Li\textsuperscript{5,4,*}\\[7pt]
{\normalsize\textsuperscript{1}Shanghai Jiao Tong University}\\
{\normalsize\textsuperscript{2}Shanghai Artificial Intelligence Laboratory}\\
{\normalsize\textsuperscript{3}Beihang University\quad
\textsuperscript{4}Northwestern Polytechnical University}\\
{\normalsize\textsuperscript{5}China Telecom}\\[4pt]
{\small\textsuperscript{*}Corresponding authors: Zhigang Wang and Xuelong Li (\href{mailto:xuelong_li@ieee.org}{\nolinkurl{xuelong_li@ieee.org}}).}%
}

%% file: masthead.tex
\definecolor{openflyrule}{HTML}{CBD6E8}
\makeatletter
\patchcmd{\@maketitle}{\null}{%
  \null
  \noindent\includegraphics[height=18pt]{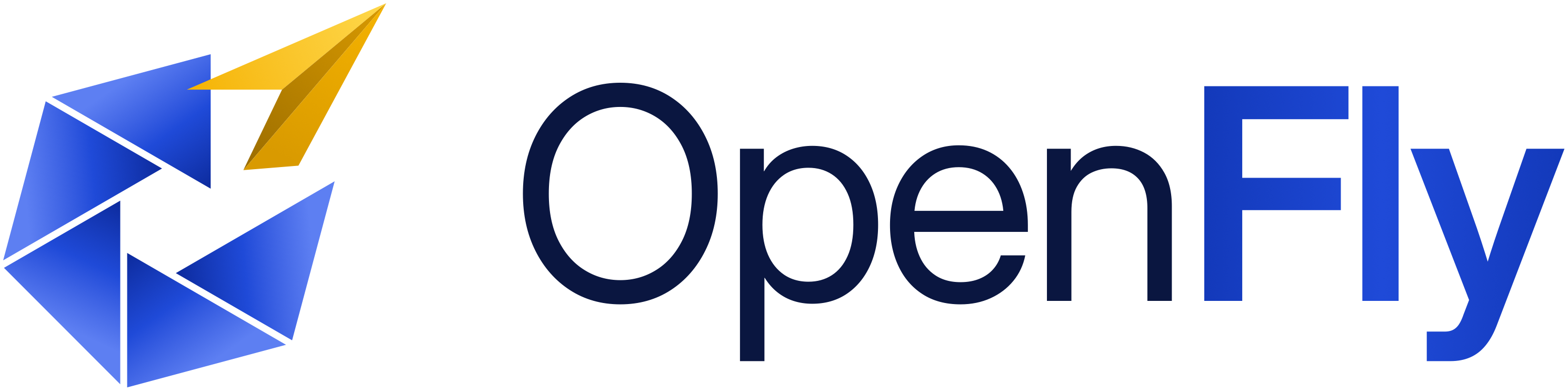}\par
  \vspace{4pt}%
  {\color{openflyrule}\hrule height 0.7pt}%
}{
}{\PackageError{SpatioSight}{Could not add OpenFly masthead}{Check the title macro in cvpr.sty.}}
\patchcmd{\@maketitle}{\vskip .375in}{\vskip 12pt}{
}{\PackageError{SpatioSight}{Could not adjust masthead spacing}{Check the title macro in cvpr.sty.}}
\makeatother

%% file: sec/0_abstract.tex
\begin{abstract}
Aerial vision-language navigation requires a UAV to translate high-level task intent into 3D actions as motion continuously changes its pose and observation. Direct-prediction vision-language-action models learn spatial regularities implicitly through action supervision, but do not explicitly model the relation between intended motion and subsequent scene geometry. This spatial understanding is particularly important for continuous flight in open 3D space without predefined route-network constraints. We introduce SpatioSight to provide spatial context aligned with intended motion, connecting task understanding and continuous flight through motion-intent-conditioned geometric prediction. The model extracts short-horizon relative motion intent from vision-language context, predicts the corresponding future 3D geometric features with a lightweight spatial world model, and combines these features with semantic context and the current state to generate fine-grained action sequences. Two-stage training separates geometric transition learning from navigation policy adaptation, allowing the policy to use predicted geometry while preserving the learned motion-to-geometry mapping. On IndoorUAV-VLA, OpenFly, and OpenFlyV2, SpatioSight achieves overall success rates of 49.53\%, 46.55\%, and 60.00\%, exceeding the strongest compared baselines by 7.77\%, 15.09\%, and 21.73\%, respectively. 
\end{abstract}

%% file: sec/1_intro.tex
\section{Introduction}

Language-guided aerial navigation connects natural-language task descriptions with continuous motion in 3D environments. Instructions such as approaching a building, following a road, or turning toward a destination specify intended changes in spatial relations between the agent and its surroundings. Executing these tasks requires coordinating 3D motion, progressing along the instructed route, and terminating at an appropriate location. AerialVLN \cite{aerialvln} and OpenFly-Series \cite{openfly,openflyv2} provide public benchmarks for studying the connection between language understanding and flight behavior. Compared with navigation that relies on predefined topological graphs or visually identifiable two-dimensional traversable surfaces, aerial navigation requires the agent to organize its motion autonomously in open 3D space. As ego-motion continuously changes the UAV's pose and first-person view, its relative distances to scene elements, observed occlusion relations, and landmark visibility can change sharply. The central challenge is therefore to translate high-level task intent into coordinated fine-grained actions as motion changes the agent's position and visual observations.

Vision-language-action (VLA) models provide a unified paradigm for generating actions from instructions and observations \cite{pi0,pi05}. In direct-prediction architectures, action supervision can teach the policy spatial regularities, but the relation between intended motion and subsequent scene geometry remains implicit. The policy must determine how to move while accounting for the spatial changes caused by that motion. During continuous flight in 3D space, anticipating how intended motion changes the UAV's spatial relations with its surroundings can provide additional guidance for action execution. As illustrated in Fig.~\ref{fig:geometric_anticipation}, predicted scene geometry offers spatial context beyond the current observation, providing a basis for relating intended movement to the spatial changes it would induce. Explicit motion-conditioned prediction thus introduces a structured intermediate representation that can support better alignment between task intent and continuous flight actions.

Predictive navigation methods have demonstrated the potential of incorporating future information into decisions. Existing approaches predict future video frames \cite{worldfly}, scene features at candidate locations \cite{lookahead}, or latent world states \cite{worldvln}. This raises a further question: what future representation should a continuous-flight policy receive, and how should that representation depend on intended motion? From the same observation, forward translation, lateral movement, and yaw rotation produce different future views and spatial relations. Predictions that support action generation should therefore account for the intended motion and capture scene properties relevant to executing it.

As illustrated in Fig.~\ref{fig:geometric_anticipation}, we introduce \textbf{SpatioSight}, connecting motion intent prediction, 3D geometric prediction, and continuous action generation. The Qwen3.5-VL backbone \cite{qwen35} encodes instructions and visual history, and a Delta Motion Head extracts short-horizon relative 3D translation and yaw change. A lightweight spatial world model predicts future scene geometry features from this intent and current VGGT-$\Omega$ features \cite{vggtomega}. A flow-matching action expert \cite{flowmatching} then combines the predicted geometry with vision-language context and the current state to generate continuous action chunks. The architecture preserves semantic conditioning while establishing an explicit motion-to-geometry prediction path, allowing the action expert to organize fine-grained execution using predicted spatial relations.

We evaluate SpatioSight on IndoorUAV-VLA \cite{indooruav} and OpenFly-Series \cite{openfly,openflyv2}, covering fine-grained indoor and large-scale outdoor navigation. Overall success rates reach 49.53\%, 46.55\%, and 60.00\% on IndoorUAV-VLA, OpenFly, and OpenFlyV2, exceeding the strongest compared baselines by 7.77, 15.09, and 21.73 \%, respectively. Trajectory analyses on OpenFly show improvements in route adherence, task progress, and navigation termination. Module ablations examine the effects of geometric features, future prediction, and motion conditioning on navigation performance. We also conduct a feature ablation study using ground-truth future observations to compare future-feature representations independently of learned prediction error.

Our contributions are threefold:
\begin{itemize}
\item \textbf{Action-oriented geometric prediction.} SpatioSight predicts future 3D geometry conditioned on short-horizon motion intent, connecting semantic task understanding with continuous flight action generation.
\item \textbf{Motion-conditioned geometry learning and policy adaptation.} We build a lightweight spatial world model in a pretrained 3D feature space and use staged training to learn motion-to-geometry transitions and integrate predicted geometry into the navigation policy.
\item \textbf{Navigation behavior and representation analysis.} Evaluations on multiple indoor and outdoor benchmarks, together with trajectory diagnostics, module ablations, and future-feature comparisons, examine how motion-conditioned geometric anticipation supports continuous navigation execution.
\end{itemize}

%% file: sec/2_related_work.tex
\section{Related Work}

\paragraph{Aerial vision-language navigation.} Aerial vision-language navigation extends natural-language task execution to three-dimensional flight environments. AerialVLN \cite{aerialvln} and OpenFly-Series \cite{openfly,openflyv2} provide outdoor navigation benchmarks, while TRAVEL \cite{travel} and IndoorUAV \cite{indooruav} further cover control settings closer to real flight and indoor three-dimensional navigation. These efforts have advanced visual history modeling, task decomposition, and continuous action generation. AeroVLA \cite{aerovla} explores end-to-end language-conditioned flight control, illustrating how general VLA architectures can integrate vision-language understanding with continuous action generation for aerial navigation.

\paragraph{Predictive navigation and world action models.} By incorporating future prediction into general VLA architectures, predictive methods use future information to support current decisions. WorldFly jointly generates future videos and navigation actions, WorldVLN autoregressively predicts short-horizon latent world states and generates waypoints, and Lookahead VLN uses neural radiance representations to predict scene features at candidate locations. LaWAM \cite{lawam} supports manipulation action generation with compact future visual features; DreamFly \cite{dreamfly} combines historical memory, receding-horizon action planning, and explicit termination to improve continuous aerial navigation. These studies explore different ways of using future observations, actions, and latent representations to support decisions, demonstrating the potential of incorporating future information into navigation.

\paragraph{Geometric representations for action generation.} Geometric representations provide scene structure and spatial relations for action generation. SpatialVLA \cite{spatialvla} learns spatial action knowledge through egocentric three-dimensional position encoding and adaptive action grids; GeoVLA \cite{geovla} fuses point-cloud representations derived from depth with vision-language features for action prediction. VLFly \cite{vlfly} uses CLIP \cite{clip} to associate language goals with RGB observations, while AeroVLA combines DINOv2 \cite{dinov2} and SigLIP \cite{siglip} for flight decisions. Through reconstruction pretraining, VGGT \cite{vggt} and VGGT-$\Omega$ extract scene structure and cross-view geometric relations from images, providing geometric priors for control policies and enabling spatial prediction from RGB observations under limited sensing resources.

%% file: sec/3_method.tex
\section{Method}

\subsection{Task Definition and Framework Overview}

\begin{figure*}[t]
\centering
\includegraphics[width=\textwidth]{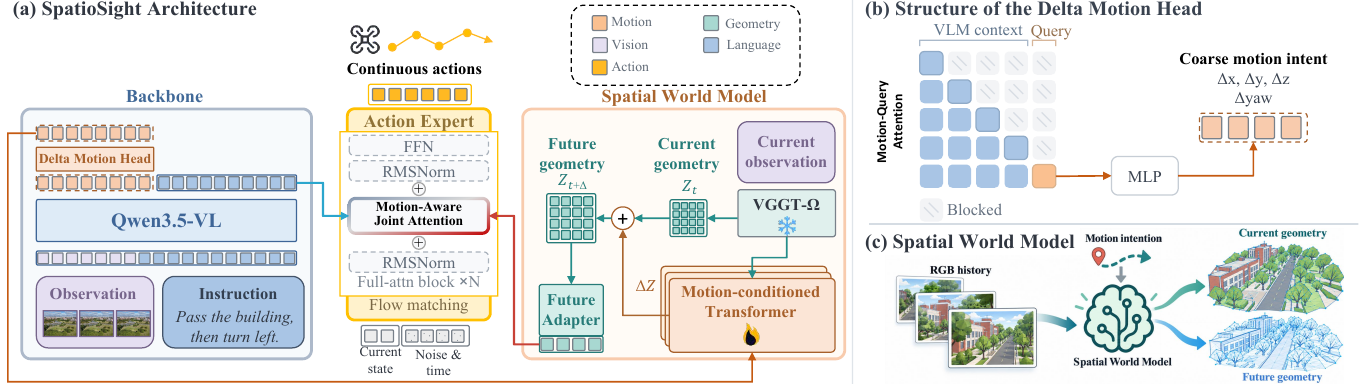}
\caption{Overview of SpatioSight. (a) The overall architecture. (b) The Delta Motion Head reads vision-language context with learnable queries to predict coarse relative motion. (c) The spatial world model predicts future geometric features conditioned on that intent.}
\label{fig:overview}
\end{figure*}

As shown in Fig.~\ref{fig:overview}, at time \(t\), the navigation policy generates a continuous action chunk \(A_t\) from a language instruction \(L\), current and recent onboard images \(I_{\leq t}\), and the current state \(s_t\). We use pretrained Qwen3.5-VL as the vision-language backbone to encode instructions and visual history, with an additional flow-matching action expert generating continuous flight actions. The vision-language context is represented as:

\begin{equation}
H_t=F_{\mathrm{VL}}(L,I_{\leq t}).
\label{eq:context}
\end{equation}

Continuous flight actions change the spatial relations between the UAV and its surroundings. To allow fine-grained action generation to account for the corresponding spatial changes, SpatioSight introduces an explicit motion-to-geometry prediction path alongside vision-language conditioning:
\[
H_t\rightarrow\hat{\mathbf m}_t\rightarrow\hat Z_{t+\Delta}\rightarrow A_t.
\]
Here, \(\hat{\mathbf m}_t\) is the short-horizon relative motion intent extracted by the Delta Motion Head, comprising three-dimensional translation and yaw change. The spatial world model predicts the future geometric representation \(\hat Z_{t+\Delta}\) conditioned on this motion intent, where \(\Delta\) denotes the prediction horizon.

The action expert fuses predicted geometry with vision-language context and the current state to generate fine-grained flight actions \(A_t\). This framework explicitly links intended movement to subsequent scene structure, providing spatial context aligned with task intent for continuous action execution.

\subsection{Motion Intent Prediction}

From the same current observation, movements of different directions and magnitudes produce different subsequent spatial relations. We extract short-horizon relative motion intent through the Delta Motion Head to provide explicit motion conditioning for geometric prediction.

As shown in Fig.~\ref{fig:overview}(a,b), learnable motion queries read the vision-language context through cross-attention in a Transformer decoder, aggregating instruction and visual history information. An MLP then maps the query representation to relative motion:

\begin{equation}
\begin{aligned}
\hat{\mathbf m}_t&=M_\theta(H_t),\\
\mathbf m_t^*&=[\Delta x_t^*,\Delta y_t^*,\Delta z_t^*,\\
&\quad\sin(\Delta\psi_t^*),\cos(\Delta\psi_t^*)].
\end{aligned}
\label{eq:motion}
\end{equation}

Three-dimensional translation is expressed in the UAV's egocentric frame, while yaw change is encoded using sine and cosine to maintain continuity across the angle boundary. We extract the corresponding relative motion \(\mathbf m_t^*\) from expert trajectories and supervise the prediction with mean squared error:

\begin{equation}
\mathcal L_{\mathrm{mot}}
=\|\hat{\mathbf m}_t-\mathbf m_t^*\|_2^2,
\label{eq:motionloss}
\end{equation}

This supervision anchors coarse motion intent to relative direction and magnitude for future geometric prediction.

\subsection{Spatial World Model Conditioned on Ego-Motion}

To provide fine-grained action generation with a spatial inductive bias toward scene structure and cross-view relations induced by action execution, we design a motion-conditioned spatial world model that predicts scene geometry representations corresponding to the UAV's intended movement, as shown in Fig.~\ref{fig:overview}(c).

The module consists of a frozen VGGT-$\Omega$ spatial encoder and a lightweight predictor. Through large-scale three-dimensional reconstruction supervision and video self-supervised learning, VGGT-$\Omega$ can extract scene structure and cross-view geometry from RGB observations.

The encoder outputs current geometry features \(Z_t\in\mathbb R^{B\times N\times D}\), where \(B\) is the batch size, \(N\) is the number of spatial tokens, and \(D\) is the encoder feature width. The predictor projects these features to hidden width \(d\) and adds two-dimensional positional encodings \cite{lawam}. A linear layer maps the five-dimensional intent \(\hat{\mathbf m}_t\) to \(c_t\in\mathbb R^d\). Each Transformer block maps \(c_t\) through SiLU and a linear layer to \(6d\) AdaLN modulation parameters for the scales, shifts, and residual gates of self-attention and the MLP:
\[
[\gamma_f,\beta_f,\alpha_f]\in\mathbb R^{3d},\qquad f\in\{\mathrm{SA},\mathrm{MLP}\}.
\]
Each sublayer updates its features as follows:

\begin{equation*}
\begin{aligned}
u_f&=(1+\gamma_f)\odot\mathrm{LN}_f(x)+\beta_f,\\
x&\leftarrow x+\alpha_f\odot f(u_f),\quad f\in\{\mathrm{SA},\mathrm{MLP}\}.
\end{aligned}
\end{equation*}

The modulation parameters are shared across spatial tokens, and self-attention and MLP updates are applied sequentially. An output projection maps the predicted residual back to encoder width \(D\), yielding the future geometric representation:

\begin{equation}
\hat Z_{t+\Delta}
=Z_t+W_\phi(Z_t,\hat{\mathbf m}_t),
\label{eq:future}
\end{equation}

Here, \(\Delta\) denotes the prediction horizon. The predictor is trained with expert relative motion \(\mathbf m_t^*\) and uses the Delta Motion Head's output at deployment. We encode the corresponding future expert observation as \(Z_{t+\Delta}^*\), giving the prediction objective:

\begin{equation}
\begin{aligned}
\mathcal L_{\mathrm{pred}}=\big\|&Z_t+W_\phi(Z_t,\mathbf m_t^*)\\
&-Z_{t+\Delta}^*\big\|_2^2.
\end{aligned}
\label{eq:predictionloss}
\end{equation}

The predicted geometric features provide the action expert with scene structure after the intended movement, allowing fine-grained action generation to reference spatial relations corresponding to the motion direction and magnitude.

\subsection{Geometric Anticipation for Continuous Action Generation}

To jointly guide fine-grained action generation with task semantics and spatial relations after intended movement, we fuse predicted geometric representations and vision-language context into the action expert to generate coordinated continuous action chunks. Motion intent conditions future geometry through the spatial world model and thereby influences action generation.

As shown in Fig.~\ref{fig:overview}(a), we design Motion-Aware Joint Attention within the action expert's Transformer blocks to fuse this information. A trainable Future Adapter maps \(\hat Z_{t+\Delta}\) into the action expert's hidden space. Future geometry tokens enter the action expert alongside the current state, noisy actions, and flow time. In the Motion-Aware Joint Attention layer, action tokens read keys and values from vision-language context and future geometry tokens to obtain task semantics and anticipated scene structure, respectively.

The action expert uses flow matching to predict a continuous sequence of waypoints \(A_t\) over a time horizon.

Conditioned on vision-language context \(H_t\), current state \(s_t\), and predicted geometry \(\hat Z_{t+\Delta}\), the action expert learns a velocity field \(v_\psi\) in action space:

\begin{equation}
\begin{aligned}
\mathcal L_{\mathrm{act}}=\mathbb E_{\tau,\epsilon}\Big[&\big\|v_\psi(A_t^\tau,\tau\mid\\
&H_t,s_t,\hat Z_{t+\Delta})-(\epsilon-A_t^*)\big\|_2^2\Big].
\end{aligned}
\label{eq:actionloss}
\end{equation}

Here, \(A_t^*\) denotes expert waypoints, \(A_t^\tau\) their noisy interpolation at flow time \(\tau\), and \(\epsilon\) Gaussian noise.

At inference, we integrate the conditional velocity field from Gaussian noise to generate continuous action chunks. The action expert thus combines task context and motion-conditioned future geometry to refine coarse movement intent into continuous translation and turning actions.

\subsection{Geometric Transition Learning and Policy Adaptation}

We use two-stage training to learn motion-conditioned geometric transitions and the navigation policy's use of predicted geometry separately.

\paragraph{Stage 1: geometric transition learning and base policy training.} In the frozen encoder's feature space, the spatial predictor learns geometric transitions from expert relative motion and corresponding future observations. The base navigation policy and Delta Motion Head jointly learn instruction-conditioned actions and relative motion intent:

\begin{equation}
\begin{aligned}
\mathcal L_{\mathrm{nav}}^{(1)}&=\mathcal L_{\mathrm{act}}^{\mathrm{base}}+\lambda_{\mathrm{mot}}\mathcal L_{\mathrm{mot}},\\
\mathcal L_{\mathrm{wm}}^{(1)}&=\mathcal L_{\mathrm{pred}}.
\end{aligned}
\label{eq:stageone}
\end{equation}

Here, \(\mathcal L_{\mathrm{act}}^{\mathrm{base}}\) is the action loss before future geometry features are integrated.

\paragraph{Stage 2: policy adaptation guided by predicted geometry.} We freeze the spatial predictor to preserve its learned motion-to-geometry mapping, while training the navigation policy and Future Adapter. The Delta Motion Head's output conditions future prediction, and the action expert learns to use geometry driven by the policy's own intent:

\begin{equation}
\mathcal L^{(2)}=\mathcal L_{\mathrm{act}}+\lambda_{\mathrm{mot}}\mathcal L_{\mathrm{mot}}.
\label{eq:stagetwo}
\end{equation}

During this stage, the Delta Motion Head continues to update, with relative-motion supervision retained to limit motion-intent semantic drift induced by task training. The spatial predictor remains frozen, so action learning operates on the established geometric transition mapping, using motion intent prediction and future geometric anticipation for fine-grained continuous action generation.

%% file: sec/4_experiments.tex
\section{Experiments}

\begin{table*}[t]
\centering
\caption{Navigation performance (\%). Overall metrics aggregate Seen/Unseen tasks (OpenFly: 1,392/404; OpenFlyV2: 800/300). Bold marks the best result. $\pi_0$, OpenFly-Agent, and AeroAct use our evaluations; other IndoorUAV-VLA/OpenFly baselines use published results.}
\label{tab:quantitative}
\footnotesize
\setlength{\tabcolsep}{2pt}
\renewcommand{\arraystretch}{1.08}
\begin{tabular*}{\textwidth}{@{\extracolsep{\fill}}lrrrr@{\hspace{8pt}}lrrrrrrrrr@{}}
\toprule
\multicolumn{5}{c}{\textbf{IndoorUAV-VLA}} & \multicolumn{10}{c}{\textbf{OpenFly}} \\
\cmidrule(lr){1-5}\cmidrule(lr){6-15}
Method & Easy & Medium & Hard & All & Method & \multicolumn{3}{c}{Seen} & \multicolumn{3}{c}{Unseen} & \multicolumn{3}{c}{All} \\
\cmidrule(lr){7-9}\cmidrule(lr){10-12}\cmidrule(lr){13-15}
 & SR$\uparrow$ & SR$\uparrow$ & SR$\uparrow$ & SR$\uparrow$ & & SR$\uparrow$ & OSR$\uparrow$ & SPL$\uparrow$ & SR$\uparrow$ & OSR$\uparrow$ & SPL$\uparrow$ & SR$\uparrow$ & OSR$\uparrow$ & SPL$\uparrow$ \\
\midrule
GPT-4o~\cite{gpt4o} & 30.30 & 4.00 & 1.96 & 11.69 & AeroAct~\cite{aeroact} & 28.09 & 61.64 & 21.90 & 30.94 & 49.50 & 23.76 & 28.73 & 58.91 & 22.32 \\
OpenVLA~\cite{openvla} & 22.52 & 1.19 & 0.00 & 7.81 & AerialVLN~\cite{aerialvln} & 16.52 & \textbf{65.66} & 14.63 & 9.65 & \textbf{68.07} & 7.93 & 14.97 & \textbf{66.20} & 13.12 \\
NaVid~\cite{navid} & 25.31 & 18.21 & 2.31 & 15.82 & Seq2Seq~\cite{vlnce} & 24.35 & 61.93 & 19.35 & 26.49 & 61.88 & 19.62 & 24.83 & 61.92 & 19.41 \\
$\pi_0$~\cite{pi0} & 58.76 & 22.91 & 7.14 & 32.13 & OpenFly-Agent~\cite{openfly} & 25.43 & 64.44 & 22.15 & 13.12 & 63.86 & 10.86 & 22.66 & 64.31 & 19.61 \\
WorldVLN~\cite{worldvln} & 49.43 & 37.72 & \textbf{41.19} & 41.76 & DreamFly~\cite{dreamfly} & 32.04 & 46.77 & 28.22 & 29.46 & 46.78 & 23.54 & 31.46 & 46.77 & 27.17 \\
\midrule
\textbf{SpatioSight} & \textbf{65.18} & \textbf{46.60} & 26.31 & \textbf{49.53} & \textbf{SpatioSight} & \textbf{47.70} & 62.21 & \textbf{41.34} & \textbf{42.57} & 51.24 & \textbf{34.95} & \textbf{46.55} & 59.74 & \textbf{39.90} \\
\bottomrule
\end{tabular*}

\par\smallskip
\begin{tabular*}{\textwidth}{@{\extracolsep{\fill}}lrrrrrrrrr@{}}
\toprule
\multicolumn{10}{c}{\textbf{OpenFlyV2}~\cite{openflyv2}} \\
\cmidrule(lr){1-10}
Method & \multicolumn{3}{c}{Seen} & \multicolumn{3}{c}{Unseen} & \multicolumn{3}{c}{All} \\
\cmidrule(lr){2-4}\cmidrule(lr){5-7}\cmidrule(lr){8-10}
 & SR$\uparrow$ & OSR$\uparrow$ & SPL$\uparrow$ & SR$\uparrow$ & OSR$\uparrow$ & SPL$\uparrow$ & SR$\uparrow$ & OSR$\uparrow$ & SPL$\uparrow$ \\
\midrule
OpenUAV~\cite{travel} & 27.38 & 28.00 & 24.32 & 23.00 & 26.00 & 21.24 & 26.18 & 27.45 & 23.48 \\
OmniNav~\cite{omninav} & 27.13 & 48.38 & 26.12 & 24.67 & 50.67 & 23.59 & 26.45 & 49.00 & 25.43 \\
AeroVLA~\cite{aerovla} & 32.50 & 35.00 & 28.61 & 27.67 & 33.33 & 26.85 & 31.18 & 34.55 & 28.13 \\
DualVLN~\cite{dualvln} & 38.88 & 50.00 & 37.25 & 36.67 & 51.67 & 35.63 & 38.27 & 50.45 & 36.81 \\
\midrule
\textbf{SpatioSight} & \textbf{66.75} & \textbf{78.12} & \textbf{65.47} & \textbf{42.00} & \textbf{64.00} & \textbf{40.60} & \textbf{60.00} & \textbf{74.27} & \textbf{58.69} \\
\bottomrule
\end{tabular*}
\end{table*}

\begin{figure*}[t]
\centering
\includegraphics[width=\textwidth]{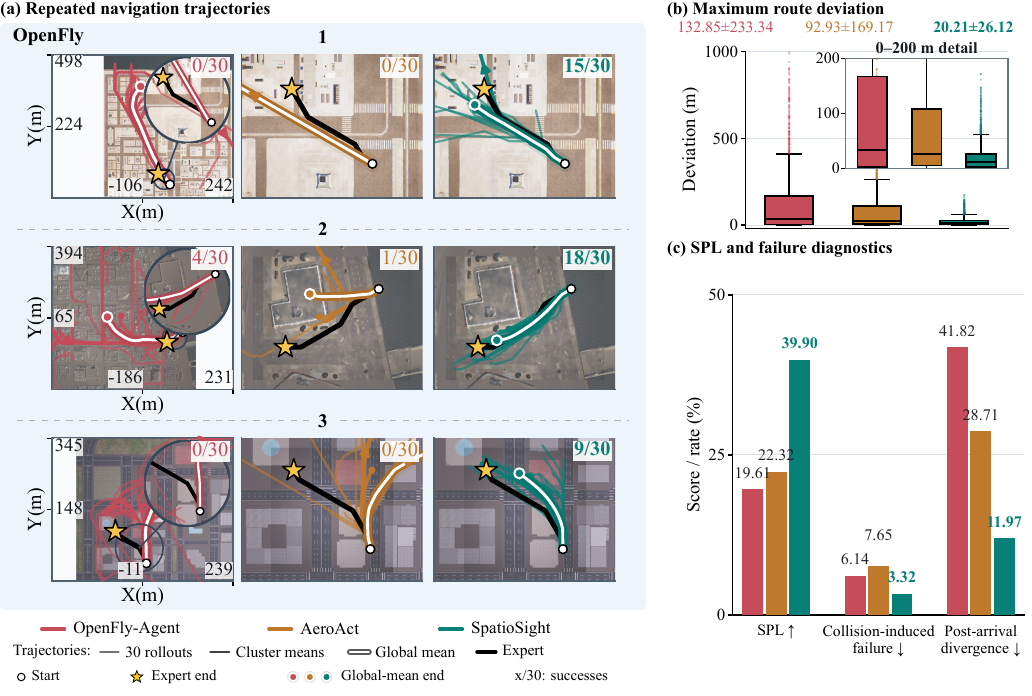}
\caption{\textbf{Repeated-rollout trajectories and navigation diagnostics.} (a) Three OpenFly tasks with 30 rollouts per method. Columns show OpenFly-Agent, AeroAct, and SpatioSight. Thin, dark, and white-centered curves denote individual rollouts, cluster means, and the cluster-size-weighted overall mean; black curves and gold stars mark expert routes and goals. Overview and local views use different scales. Badges report successful rollouts out of 30. (b) Maximum route deviation on 1,796 OpenFly tasks; labels give mean $\pm$ SD. (c) SPL, collision-induced failure rate, and post-arrival divergence rate on OpenFly.}
\label{fig:trajectory_execution}
\end{figure*}

\begin{figure*}[!tb]
\centering
\includegraphics[width=\textwidth]{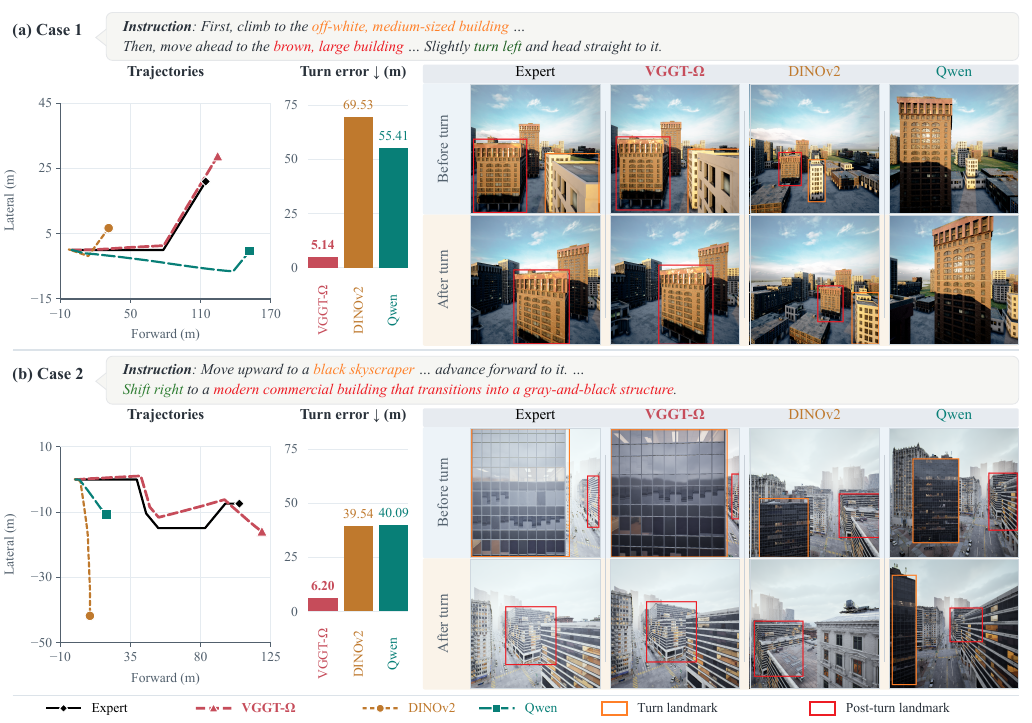}
\caption{Feature-study visualizations on two aerial navigation episodes. Each row shows four planar trajectories and first-turn position errors relative to the expert on the left, and Expert, VGGT-$\Omega$, DINOv2, and Qwen views before (top) and after (bottom) the turn on the right. Markers denote trajectory endpoints. Orange boxes identify turn-associated landmarks; red boxes identify those expected after turning. Views without boxes have neither landmark in view.}
\label{fig:feature_ablation}
\end{figure*}

\begin{figure}[!t]
\centering
\includegraphics[width=\columnwidth]{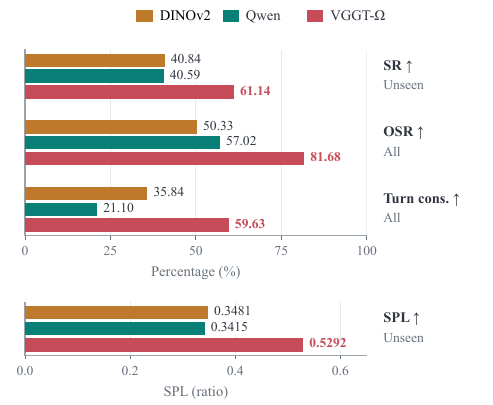}
\caption{Future-feature study using expert future views, reporting unseen SR, overall OSR, first-turn consistency, and unseen SPL. Bars follow the fixed DINOv2, Qwen, VGGT-$\Omega$ order from top to bottom.}
\label{fig:feature_metrics}
\end{figure}

We evaluate SpatioSight on indoor and outdoor aerial navigation datasets, analyzing its navigation performance, route adherence and navigation execution, and the effects of geometric features, future prediction, and motion conditioning.

\noindent\textbf{Implementation details.} Motion-intent and future-geometry prediction use \(\Delta=2,4,3\) on OpenFly, OpenFlyV2, and IndoorUAV-VLA, respectively, to account for action granularity and maintain comparable relative motion magnitudes. Flow-matching inference uses \(\Delta\) steps. Both training stages use a motion loss weight of \(\lambda_{\mathrm{mot}}=0.2\).

\subsection{Quantitative Evaluation on Public Benchmarks}

Table~\ref{tab:quantitative} compares navigation performance on IndoorUAV-VLA and OpenFly-Series, covering fine-grained indoor execution and large-scale outdoor navigation. IndoorUAV-VLA reports success rate (SR) by task difficulty; the outdoor benchmarks additionally report oracle success rate (OSR) and success weighted by path length (SPL). OSR measures whether a trajectory visits the goal region, while SR further requires successful termination within that region.

\noindent\textbf{IndoorUAV-VLA.} SpatioSight achieves an overall SR of 49.53\%, exceeding the strongest baseline, WorldVLN, by 7.77 \%. Easy and Medium SR reach 65.18\% and 46.60\%, improving over the strongest baseline on each split by 6.42 and 8.88 \%, respectively. Medium instructions combine two action types, requiring the policy to coordinate changes in position and motion direction throughout execution. This improvement indicates that SpatioSight can better translate compound instructions into continuous actions.

\noindent\textbf{OpenFly-Series.} OpenFly-Series comprises OpenFly \cite{openfly} and OpenFlyV2 \cite{openflyv2}. Building on OpenFly, OpenFlyV2 further refines the instructions and action space. On OpenFly, SpatioSight achieves overall SR and SPL of 46.55\% and 39.90\%, improving over DreamFly by 15.09 and 12.73 \%. Unseen SR and SPL reach 42.57\% and 34.95\%, exceeding the strongest baseline by 11.63 and 11.19 \%, respectively. On OpenFlyV2, overall SR and SPL reach 60.00\% and 58.69\%, improving over DualVLN \cite{dualvln} by 21.73 and 21.88 \%. Unseen SR and SPL reach 42.00\% and 40.60\%, exceeding the strongest baseline by 5.33 and 4.97 \%.

Across both datasets in OpenFly-Series, SpatioSight consistently improves navigation success and path efficiency, with these gains retained in unseen environments.

\input{sec/4_2_trajectory_execution}
\input{sec/4_3_module_ablation}
\input{sec/4_3_feature_ablation}

%% file: sec/4_2_trajectory_execution.tex
\subsection{Route Adherence and Navigation Execution}

As shown in Fig.~\ref{fig:trajectory_execution}, we compare SpatioSight with two representative approaches, OpenFly-Agent and AeroAct \cite{aeroact}, on the large-scale outdoor OpenFly dataset to analyze how spatial understanding affects route execution and navigation termination.

\noindent\textbf{Route adherence and navigation efficiency.} We define maximum route deviation as the maximum nearest 3D distance from executed positions to the expert trajectory. Across 1,796 OpenFly tasks, this metric is 132.85$\pm$233.34\,m for OpenFly-Agent and 92.93$\pm$169.17\,m for AeroAct. SpatioSight achieves 20.21$\pm$26.12\,m, an 84.8\% mean reduction relative to OpenFly-Agent (Fig.~\ref{fig:trajectory_execution}(b)). SPL combines successful completion and path efficiency: SpatioSight achieves 39.90\%, versus 19.61\% for OpenFly-Agent and 22.32\% for AeroAct (Fig.~\ref{fig:trajectory_execution}(c)). These results indicate that closer route adherence accompanies more efficient successful navigation. The visualized trajectories in Fig.~\ref{fig:trajectory_execution}(a) illustrate this relationship: for each of the three test cases, we perform 30 rollouts per policy using sampling with different random seeds to examine its behavioral distribution. OpenFly-Agent and AeroAct exhibit greater uncertainty, resulting in fewer successful rollouts and trajectories that deviate further from the expert routes. In contrast, SpatioSight completes tasks more frequently, with tighter, more stable trajectories closer to the expert routes.

\noindent\textbf{Collision-induced failures and post-arrival divergence.} On OpenFly tasks, SpatioSight reduces the collision-induced failure rate from OpenFly-Agent's 6.14\% to 3.32\%, a reduction of 45.9\%. The post-arrival divergence rate decreases from 41.82\% to 11.97\%, a reduction of 71.4\% (Fig.~\ref{fig:trajectory_execution}(c)). Post-arrival divergence means entering the goal region within a horizontal distance of 25\,m but ending outside it. Both failure rates are also lower than AeroAct's. Together, lower route deviation, higher SPL, and fewer collision-induced failures and post-arrival departures indicate more coordinated route execution and goal termination.

Motion-conditioned geometric anticipation explicitly links task-required movement to anticipated scene structure, providing a common spatial basis for task progress, route execution, and termination. SpatioSight's advantage is thus to refine high-level task intent more accurately into continuous three-dimensional motion, keeping executed trajectories aligned with the instructed route and goal position throughout task progress.

%% file: sec/4_3_module_ablation.tex
\setcounter{subsection}{2}
\subsection{Ablation Studies}

\paragraph{Module effectiveness.}
We compare baseline with two ablation variants on OpenFlyV2. Baseline consists only of the vision-language backbone and flow-matching action expert. Current-feature injection passes current VGGT-$\Omega$ features through the Future Adapter directly into Motion-Aware Joint Attention. In the spatial world model without motion conditioning, the predictor still takes current geometry features \(Z_t\) as input, but its learnable queries can read only text features from the vision-language context. These replace coarse motion intent as the prediction condition, without explicitly incorporating visual observation information or motion intent.

Table~\ref{tab:module_ablation} shows that current-feature injection raises baseline SR from 49.73\% to 55.00\%, indicating better action execution with geometric information. Prediction without motion conditioning increases OSR but reduces SR to 42.45\%: task semantics alone struggle to provide spatial context aligned with intended movement, and inaccurate predictions can partly disrupt fine-grained action decisions. Full SpatioSight raises SR to 60.00\%, improving over current-feature injection by 5.00\%. These results show that coarse-motion-conditioned geometric anticipation links intended movement to subsequent scene structure, providing more effective spatial context for continuous action generation.

\begin{table}[t]
\centering
\caption{Module ablation on OpenFlyV2 (\%).}
\label{tab:module_ablation}
\footnotesize
\setlength{\tabcolsep}{2pt}
\renewcommand{\arraystretch}{1.12}
\begin{tabular*}{\columnwidth}{@{\extracolsep{\fill}}lrr@{}}
\toprule
Policy & SR$\uparrow$ & OSR$\uparrow$ \\
\midrule
Baseline & 49.73 & 53.91 \\
Current VGGT-$\Omega$~\cite{vggtomega} features & 55.00 & 63.82 \\
WM w/o motion conditioning & 42.45 & 54.64 \\
\textbf{SpatioSight} & \textbf{60.00} & \textbf{74.27} \\
\bottomrule
\end{tabular*}
\end{table}

\paragraph{Motion intent prediction capability.}
We randomly sample 30,000 time steps from expert trajectories in the OpenFlyV2 test set to evaluate the Delta Motion Head's ability to predict relative motion intent. At a prediction horizon of \(\Delta=4\), the expert trajectories have a mean displacement and yaw-change magnitude of 11.258\,m and $4.471^\circ$, respectively. The Delta Motion Head achieves a displacement RMSE of 0.782\,m and a yaw MAE of $0.995^\circ$, corresponding to 6.95\% and 22.25\% of the respective mean motion magnitudes. These results show that the Delta Motion Head can estimate the direction and magnitude of short-horizon movement with reasonable accuracy, providing reliable motion conditioning for the spatial world model.

%% file: sec/4_3_feature_ablation.tex
\paragraph{Future-Feature Ablation Study.}

To independently compare the capabilities of future representations, we extract VGGT-$\Omega$, DINOv2, and Qwen features from ground-truth observations at \(t+\Delta \) along expert trajectories and inject them into the action expert during training and evaluation to test the performance upper bounds under different future features. The three policies are trained independently with identical hyperparameters and compared at equal training steps. First-turn consistency is the proportion of 929 tasks with expert first turns of at least $30^\circ$ and at least 10\,m of travel before and after, for which the policy matches the expert turn direction with an XY location error of at most 10\,m and a total yaw-change error of at most $15^\circ$. Policy turns require at least $25^\circ$ of cumulative yaw change; turn locations are the action endpoints at 50\% of accumulated rotation, and missing turns count as inconsistent.

As shown in Fig.~\ref{fig:feature_metrics}, VGGT-$\Omega$ outperforms DINOv2 and Qwen on OpenFly in Unseen SR, Unseen SPL, overall OSR, and first-turn consistency. Its Unseen SR reaches 61.14\% and first-turn consistency reaches 59.63\%, exceeding the best of the two alternative representations by 20.30 and 23.79 \%, respectively.

Fig.~\ref{fig:feature_ablation} shows two representative episodes requiring substantial turns. The VGGT-$\Omega$-conditioned policy stays close to the expert in both turn location and subsequent route. DINOv2 turns prematurely in both episodes, while Qwen turns prematurely in one and executes the turn only after passing the expert turn location in the other, leading to route deviation and task failure.

These results show that future representations provide more than subsequent visual information: their geometric structure also directly affects maneuver placement and route execution. Compared with conventional visual-semantic features, native three-dimensional geometry provides more effective spatial context for continuous action generation and more precise information for fine-grained action generation.

%% file: sec/5_conclusion.tex
\section{Conclusion}

We presented SpatioSight, which connects language-based task understanding with continuous flight action generation through motion-intent-conditioned geometric anticipation. The model first extracts short-horizon relative motion intent and then predicts the corresponding future three-dimensional geometric features, providing the action expert with spatial context aligned with intended movement. Two-stage training separates geometric transition learning from policy adaptation, allowing the navigation policy to use predicted geometry while preserving the learned motion-to-geometry mapping. Indoor and outdoor benchmarks, trajectory diagnostics, and ablation studies show that the framework improves task progress, action execution, and goal termination. The feature ablation study further verifies the advantages of native three-dimensional geometric representations for turn control and route adherence. These results indicate that explicitly linking task-required movement to the spatial changes it induces helps the policy translate high-level language intent into continuous three-dimensional motion that better aligns with the instructed route and goal position. Future work will focus on enabling edge inference and onboard UAV deployment of navigation models with spatial understanding and prediction capabilities while maintaining inference speed and accuracy.

%% file: supplementary/sec/implementation.tex
\section{Implementation and Evaluation Details}
\label{sec:supp_implementation}

We evaluate SpatioSight on OpenFly~\cite{openfly}, OpenFlyV2~\cite{openflyv2}, and IndoorUAV-VLA~\cite{indooruav}. Their hyperparameters, training settings, and evaluation interfaces are described below.

\subsection{Visual History and Delta Motion Head Prediction Horizon}
The vision--language model uses the current observation and up to four recent historical frames, whereas the spatial world model uses up to nine frames to provide sufficient multi-view information for stable VGGT-$\Omega$ geometry encoding.

We set the Delta Motion Head prediction horizon to $\Delta=2,4,3$ on OpenFly, OpenFlyV2, and IndoorUAV-VLA, respectively. OpenFly and OpenFlyV2 cover broadly similar outdoor environments, with kilometer-scale urban blocks. OpenFlyV2 contains cross-block navigation tasks with an average expert path length of approximately 200\,m. A four-step prediction horizon corresponds to approximately 12\,m of future motion, covering local movement around neighboring buildings. This window retains visual continuity while providing future spatial information relevant to occlusion and stopping. Following the same principle, we use a two-step horizon for OpenFly because its actions are approximately twice as coarse as those in OpenFlyV2.

IndoorUAV-VLA uses indoor scene assets, including Matterport3D~\cite{matterport3d} environments. A typical room measures approximately $5\times4$\,m, while a small compartment measures approximately $2\times1.5$\,m. Tasks involve moving within or between rooms, ascending or descending around beds, and traversing corridors. The average expert path length is approximately 2.2\,m, with a mean translation of 0.118\,m per action step. Motion in these confined spaces often produces sharper changes in visual observations. We therefore use a three-step horizon to model the spatial transition between current and future observations.

\begin{figure}[!htbp]
\centering
\includegraphics[width=\columnwidth]{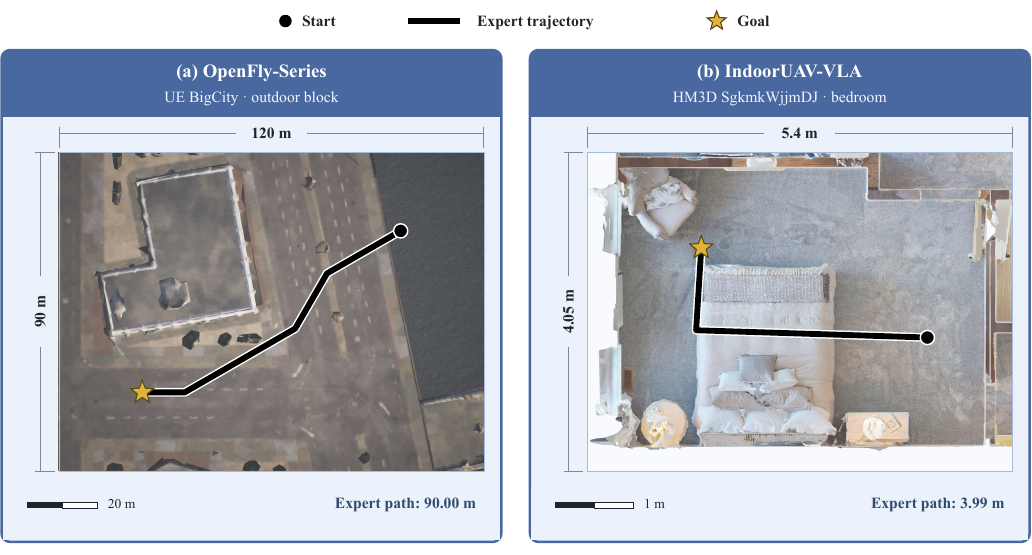}
\caption{Representative spatial scales in (a) an OpenFly-Series outdoor block and (b) an IndoorUAV-VLA bedroom, with expert trajectories overlaid. Dimension annotations and scale bars indicate the size of the displayed regions in meters.}
\label{fig:supp_scene_scale}
\end{figure}

Figure~\ref{fig:supp_scene_scale} visualizes representative outdoor and indoor spatial scales together with expert trajectories.

\subsection{Spatial World Model}
The spatial world model consists of a spatial feature encoder and a motion-conditioned geometry predictor. At each navigation step, the encoder uses VGGT-$\Omega$~\cite{vggtomega} to process up to nine recent observations and extract scene structure and cross-view geometric relations. We retain the encoder backbone and remove its camera, depth, and text-alignment output heads. Images follow the encoder's cropping and resizing rules, with the resolution parameter set to 512 and both dimensions aligned to multiples of 16 to balance feature quality and computational efficiency.

VGGT-$\Omega$ progressively aggregates multi-view spatial information through frame-wise and cross-frame attention, trained with reconstruction and cross-view matching objectives. The matching loss directly supervises the final-layer tokens, promoting feature consistency between corresponding 3D locations. We therefore use spatial patch features from layer 24, which have undergone the full sequence of cross-frame interactions and receive direct geometric matching supervision. Adaptive average pooling produces a $4\times4$ grid as input to the spatial predictor.

During navigation, newly observed images update the history window. Previously computed single-frame patch features are cached for reuse. When the window changes, the encoder performs cross-frame aggregation over the updated history to obtain the current geometric representation. Table~\ref{tab:supp_geometry} lists the geometry and motion-head settings.

\begin{table}[t]
\centering
\caption{Shared geometry and motion-head settings.}
\label{tab:supp_geometry}
\small
\begin{tabularx}{\columnwidth}{@{}lX@{}}
\toprule
Setting & Shared configuration \\
\midrule
Geometry feature layer & 24 \\
Spatial token grid & $4\times4$ (16 tokens) \\
Geometry feature width & 2048 \\
Motion-intent decoder & 2 layers; width 512; 8 attention heads \\
\bottomrule
\end{tabularx}
\end{table}

\subsection{Training Configuration}
For all three datasets, the vision--language backbone is initialized from pretrained Qwen3.5-0.8B~\cite{qwen35}, and we train the action expert and Delta Motion Head. Training uses BF16 precision.

During base-policy training, expert relative motion supervises the Delta Motion Head so that its outputs encode meaningful directions and magnitudes. Joint adaptation with the spatial predictor retains this supervision to preserve the semantics of the motion intent supplied to the predictor. The motion loss weight is 0.2 in both stages.

We optimize the navigation policy with AdamW~\cite{adamw} and a weight decay of 0.1. The learning rate warms up over the first 0.1\% of training steps and then follows cosine decay. During joint adaptation, we reduce the learning rate of the trained policy and assign a separate learning rate to the newly introduced Future Adapter, allowing the policy to learn to use predicted geometry while retaining its existing navigation capabilities.

\subsection{Evaluation Execution and Statistical Scope}
Across all three datasets, the policy generates action chunks using five flow-matching~\cite{flowmatching} denoising steps and performs inference again after execution with updated observations. Execution ends early when the stopping condition is triggered or the action budget is exhausted. OpenFly-Series follows the official evaluation protocols, whereas the IndoorUAV-VLA evaluation scripts are modified to address the following issues.

The released IndoorUAV-VLA controller terminates an episode using the ground-truth goal when the position error is at most 0.1\,m and the heading error is at most $30^{\circ}$. Its offline scorer additionally treats consecutive movements below 0.15\,m and $15^{\circ}$ as stopping and truncates subsequent trajectory states. These rules can mistake small corrective movements for termination or discard erroneous motion after arrival, counting a failed final state as success. For path execution, the released $\pi_0$~\cite{pi0} runner predicts ten poses but executes only the last one, leaving the intermediate path unchecked and potentially obscuring geometric crossings in confined indoor environments.

Following continuous-navigation evaluation practices such as those used in OpenFly, we remove ground-truth-assisted termination and post-hoc trajectory truncation, compute success from the actual final executed state, retain the full executed route, and supplement the analysis with geometric crossing detection. These changes make the evaluation more directly reflect autonomous termination, route execution, and spatial feasibility. IndoorUAV-VLA retains the official success thresholds and uses a budget of 80 action steps. Budgets count actions actually executed by the policy; a stopping condition ends the current chunk early. Geometric crossings are reported as an additional route-analysis measure.

We also evaluate publicly released methods with their available weights and inference interfaces to examine the impact of the revised evaluation. For WorldVLN~\cite{worldvln}, actual-terminal SR is 7.38\% over 9,358 IndoorUAV-VLA tasks, below its reported 41.76\%. Although 46.93\% of these trajectories reach states satisfying the goal position and heading criteria, only 7.38\% still satisfy them at the actual endpoint. This also illustrates the problems that can be obscured when the released IndoorUAV-VLA evaluation scripts use ground-truth-assisted stopping and post-hoc trajectory truncation. For fair comparison, these re-evaluation results are provided only in the supplementary material as a reference, while WorldVLN's published results are retained in the main paper. SpatioSight still achieves an SR of 49.53\% without ground-truth-assisted stopping and with scoring based on the actual endpoint, exceeding the reported results of the methods listed in the main paper and demonstrating the effectiveness of our approach in autonomous navigation execution.

The route-deviation means and standard deviations in Fig.~3 of the main paper are computed per task over all OpenFly evaluation tasks, including failures. Collision flags are determined by testing segments between consecutive executed positions for intersection with the scene point cloud. Collision-related failure and post-arrival divergence rates use the same 1,595 tasks with collision-detection records.

%% file: supplementary/sec/deployment.tex
\section{Edge and Cloud Inference and UAV Deployment}
\label{sec:supp_deployment}

\begin{figure*}[!t]
\centering
\includegraphics[width=0.80\textwidth]{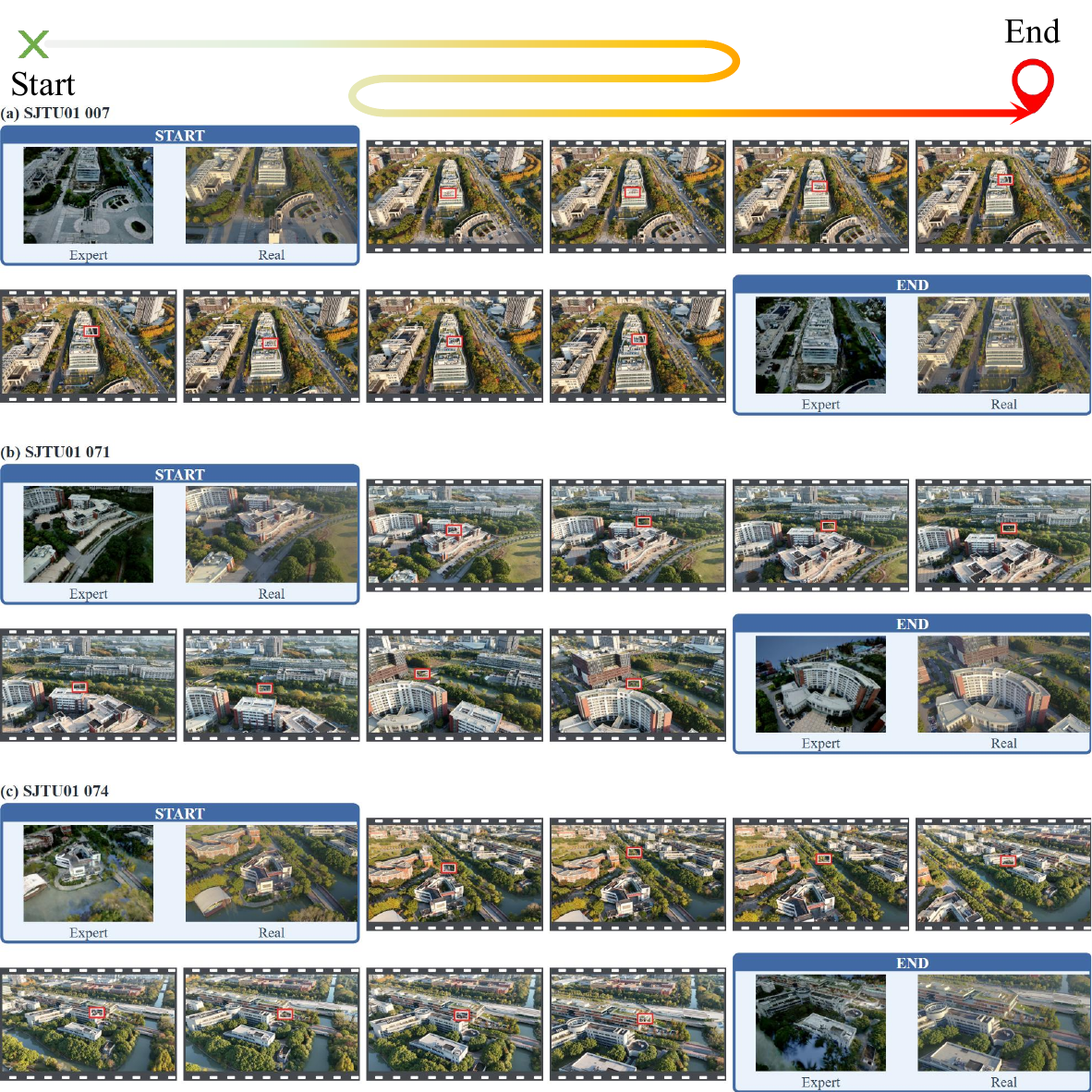}
\caption{Real-world navigation on (a) SJTU01 007, (b) SJTU01 071, and (c) SJTU01 074. Expert and real-world views are compared at the start and end of each task, alongside intermediate flight observations. Red boxes mark the UAV in third-person views.}
\label{fig:supp_real_world}
\end{figure*}

\subsection{System and Execution Pipeline}
We deploy SpatioSight through both edge and cloud inference. For edge inference, the model runs on an Orin NX 16GB development board mounted on a DJI Matrice 30T. Task instructions are entered through the remote controller. Monocular RGB images, state feedback, and model-generated control commands are exchanged between the board and the flight controller through the DJI Payload SDK and ROS~2.

For cloud inference, the model runs on a remote server equipped with an NVIDIA RTX 4090, while the edge device acquires observations and executes flight commands. An onboard 4G module connects the device to the server. The Orin NX packages observations, state, and instructions and uploads them through HTTPS. The server maintains each task's visual history, performs BF16 inference, and returns a continuous action chunk and stop components. The edge device then converts coordinates, tracks the trajectory, and sends flight-control commands. To reduce transmission overhead, images are resized to $896\times896$ and JPEG encoded. Vision--language inputs contain up to four recent historical images and the current frame; VGGT-$\Omega$ uses up to nine observations.

To reduce waiting between action chunks, the system processes the latest observation and state while executing the current trajectory and generates the next chunk in advance. It trims overlapping actions according to the movement completed during inference. The next prepared segment begins after the current segment finishes, and visual history is updated from actual execution feedback.

Cloud inference predicts 12 actions per call and normally executes at least the first four. When individual movements are short, up to 12 actions can be executed before continuing with the trimmed next chunk. Model control ends on a predicted stop signal. Recoverable request errors allow up to three additional retries; exhausted retries end model control. Low-level trajectory control runs at 50\,Hz.

\subsection{Inference Latency and Continuous Execution}
\noindent\textbf{Edge inference.} We accelerate Orin NX inference through operator fusion and CUDA Graphs. Table~\ref{tab:supp_edge_acceleration} reports full inference latency and nine-frame VGGT-$\Omega$ aggregation latency before and after acceleration.

\begin{table}[!htb]
\centering
\caption{Orin NX inference latency before and after acceleration.}
\label{tab:supp_edge_acceleration}
\small
\begin{tabularx}{\columnwidth}{@{}Xrr@{}}
\toprule
Measurement & Original & Accelerated \\
\midrule
Full inference & 5.602\,s & \textbf{3.989\,s} \\
VGGT-$\Omega$ nine-frame aggregation & 4.203\,s & \textbf{2.619\,s} \\
\bottomrule
\end{tabularx}
\end{table}

Table~\ref{tab:supp_edge_modules} breaks down the latency of the original implementation. The motion-intent and future-prediction bridge comprises the Delta Motion Head, spatial predictor, and Future Adapter. The spatial predictor alone takes approximately 0.019\,s. Geometry encoding dominates edge inference latency, while future-feature prediction introduces relatively little additional computation.

\begin{table}[!htb]
\centering
\caption{Module latency of the original Orin NX implementation.}
\label{tab:supp_edge_modules}
\small
\begin{tabularx}{\columnwidth}{@{}Xr@{}}
\toprule
Module & Mean latency \\
\midrule
VGGT-$\Omega$ spatial encoding & 4.471\,s \\
Vision--language prefix computation & 0.270\,s \\
Motion-intent and future-prediction bridge & 0.029\,s \\
Action expert & 0.674\,s \\
Full model with complete geometry history & $\approx$5.6\,s \\
\bottomrule
\end{tabularx}
\end{table}

\noindent\textbf{Cloud inference.} Full model computation on the RTX 4090 takes approximately 0.415\,s. Including observation upload, action download, and response parsing, requests with complete history take 1.135\,s on average. Including current-image encoding and packaging increases this to 1.155\,s, as summarized in Table~\ref{tab:supp_cloud_latency}.

\begin{table}[!htb]
\centering
\caption{RTX 4090 cloud inference and request latency.}
\label{tab:supp_cloud_latency}
\small
\begin{tabularx}{\columnwidth}{@{}Xr@{}}
\toprule
Measurement & Mean latency \\
\midrule
Full model with complete geometry history & 0.415\,s \\
Network request, action return, and parsing & 1.135\,s \\
Including current-image encoding and packaging & 1.155\,s \\
\bottomrule
\end{tabularx}
\end{table}

Edge timings correspond to a two-action model version, whereas cloud timings correspond to a twelve-action version. Cloud deployment uses a horizontal cruise-speed target of 3\,m/s and requests the next segment when the estimated remaining execution time reaches 1.5\,s.

Even after operator fusion and acceleration, VGGT-$\Omega$ remains the main bottleneck on Orin NX, with latency too high for the intended continuous execution. We therefore use cloud inference for UAV deployment, accounting for both end-to-end request latency and continuous-control requirements.

\subsection{Real-World Experiment Records}
We select three OpenFlyV2 test cases with clear targets and instructions well aligned with visual observations: SJTU01 007, SJTU01 071, and SJTU01 074.

Figure~\ref{fig:supp_real_world} illustrates execution in the three settings. Comparing the initial and final observations with the corresponding expert trajectory, we manually confirm successful navigation in all three cases. Relative to simulation, real flights contain more frequent small heading adjustments. Differences in lighting between real and simulated scenes, together with segment splicing, contribute to this behavior.

The three real-world flights take 40, 61, and 68 execution steps, respectively, compared with 25, 53, and 57 steps along the corresponding expert trajectories. These step counts remain within an acceptable range, indicating that SpatioSight can select efficient navigation routes. Overall, these experiments demonstrate successful UAV deployment while maintaining approximately real-time execution.

First-person and third-person recordings document the complete real-world executions.